\documentclass[10pt,twocolumn,letterpaper]{article}
\usepackage[pagenumbers]{cvpr}
\usepackage[pass]{geometry}
\usepackage{graphicx}
\usepackage{amsmath}
\usepackage{amssymb}
\usepackage{booktabs}
\usepackage{multirow}
\usepackage{xcolor}
\usepackage[breaklinks,colorlinks,linkcolor=blue,citecolor=blue,urlcolor=blue]{hyperref}

\def\ours{ORBIT}
\def\ourssg{ORBIT-SG}
\def\ourscv{ORBIT-CV}

\title{One Model, Two Failure Modes: Near-Orthogonal Hallucination\\ Directions in Large Vision-Language Models}

\author{%
    Ming Feng\textsuperscript{1}, guanghui Pan\textsuperscript{2}, Liangjie Zhao\textsuperscript{3}, LIAO WENJIE\textsuperscript{4}, Jiaqing Lyu\textsuperscript{5}\\[0.35em]
    {\normalsize \textsuperscript{1} University of the Chinese Academy of Sciences}\\
    {\normalsize \textsuperscript{2} Beijing Institute of Technology}\\
    {\normalsize \textsuperscript{3} University of Adelaide}\\
    {\normalsize \textsuperscript{4} Guangdong OPPO Mobile Telecommunications Corp.,Ltd.}\\
    {\normalsize \textsuperscript{5} Tsinghua University}
}
\hypersetup{pdfauthor={Ming Feng, guanghui Pan, Liangjie Zhao, LIAO WENJIE, Jiaqing Lyu}}

\hypersetup{pdftitle={One Model, Two Failure Modes: Near-Orthogonal Hallucination Directions in Large Vision-Language Models}}

\begin{document}
\maketitle

\begin{abstract}
Large vision-language models (LVLMs) hallucinate objects in two regimes: \emph{open generation} (free-form captioning) and \emph{factual probes} (binary existence judgment). Mitigations validated in one regime routinely fail to transfer to the other; the reason is unknown. Here we give a geometric answer. Across three architectures, the hallucination subspace of open generation and the evidence subspace of factual probes sit at mean principal angles of $79$--$86.5^\circ$ at every probed layer, within a few degrees of a random baseline yet far above within-task split-half angles. The separation is causal: factual directions leave open-generation CHAIRs essentially unchanged while the aligned direction reaches $12.5\%$ from $22.5\%$, and the open-generation direction changes at most one of $9{,}000$ POPE decisions. As a corollary, \ours{} combines task-aligned soft-gated steering (\ourssg{}) with conservative claim verification (\ourscv{}), training-free on one frozen model. On LLaVA-1.5 it reduces CHAIRs from $59.6\%$ to $11.8\%$ under the 512-token protocol, an $80\%$ relative reduction with captions \emph{longer} than base. Evaluation paradigm, more than model family or method design, is the first-order variable in object-hallucination mitigation.
\end{abstract}

\begin{figure}[t]
  \centering
  \includegraphics[width=\linewidth]{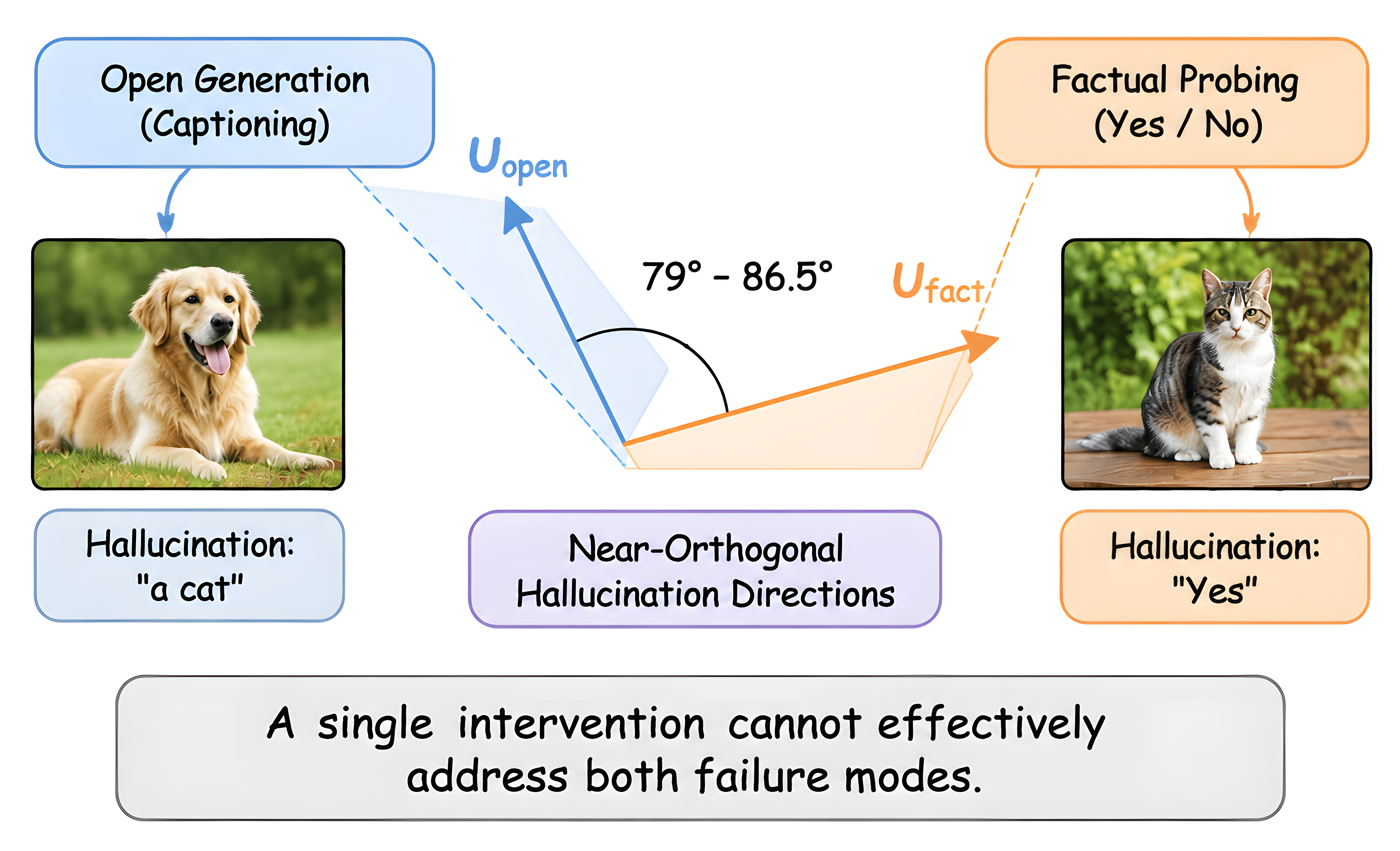}
  \caption{Two near-orthogonal hallucination directions. Open generation (captioning) hallucinates a non-present object (``a cat'' on a dog image), while factual probing answers the existence question affirmatively (``Yes''); the hidden-state directions steering each failure mode, $\mathbf{U}_{\mathrm{open}}$ and $\mathbf{U}_{\mathrm{fact}}$, are near-orthogonal ($79$--$86.5^\circ$). A single intervention therefore cannot address both failure modes.}
  \label{fig:teaser}
\end{figure}

\section{Introduction}
\label{sec:intro}

Large vision-language models (LVLMs)~\citep{liu2023llava,liu2024improved,chen2024internvl,li2023blip2} persistently \emph{hallucinate}: they describe objects absent from the input image~\citep{rohrbach2018chair,li2023pope,liu2024survey}. Training-free mitigations span contrastive decoding~\citep{leng2024vcd,chuang2024dola,wang2025deco,chen2024halc}, attention re-allocation~\citep{huang2024opera,favero2024multi}, representation steering~\citep{liu2025vti,dong2025viti,yang2025nullu,lin2026hulledit}, and post-hoc correction~\citep{yin2023woodpecker,zhou2023lure}; adversarial iterative re-training~\citep{zhao2026hait} attacks the same failure from the weight side. Yet one pattern recurs. Logit-level methods such as VCD and DoLa leave open-generation CHAIRs essentially unchanged, steering vectors tuned on POPE-style probes have little effect on CHAIR, and gains under one decoding budget evaporate under another~\citep{bendre2026rethinking}.

We ask \emph{why}: do open-generation captioning and factual yes/no probing expose one shared failure mode, or two distinct ones (Fig.~\ref{fig:teaser})? If the regimes share a hallucination direction in hidden-state space, one intervention should fix both. If not, no single steering vector can address both, and mitigation must be designed per paradigm.

We answer geometrically. For each architecture we construct two subspaces of decoder hidden states: $\mathcal{U}_{\mathrm{open}}$, spanned by the states of hallucinated object tokens in open-generation captions plus a contrastive complement for centering, and $\mathcal{U}_{\mathrm{fact}}$, the evidence residual subspace extracted from binary existence probes after removing a no-image prior component. Three controls separate task structure from estimation noise: bootstrap over resampled estimation sets, a dimension-matched random-subspace baseline, and within-task split-half angles. Across LLaVA-1.5-7B, Qwen3-VL-8B, and InternVL2-8B, the mean principal angle is $79$--$86.5^\circ$ at every probed layer, while split-half angles within either task are far smaller ($26$--$65^\circ$; per-model detail in \S\ref{sec:geometry}). The geometry is a property of the task boundary, not of a model or a layer. Two observations elevate this from description to mechanism. The directions are \emph{causally} dissociated: steering open generation with a factual direction moves CHAIRs from $22.5\%$ to at best $21.4\%$, while the task-aligned direction reaches $12.5\%$; steering POPE with the open-generation direction changes at most one of the $9{,}000$ yes/no decisions, even with its soft gate forced fully open. And the open-generation direction $\mathbf{d}$ places $91$--$98\%$ of its norm outside the factual evidence subspace, so there is almost nothing for a shared intervention to act on.

As a corollary of this geometry we build \ours{} (\textbf{O}bject \textbf{R}epresentation-\textbf{B}ased \textbf{I}nference-\textbf{T}ime steering), a training-free framework with task-aligned operating points. For open generation, \ourssg{} subtracts a soft-gated, strength-amplified component along the estimated hallucination direction $\mathbf{d}$, firing only at hallucination-typical states; \ourscv{} then extracts object claims from the steered caption and conservatively removes those the same frozen model cannot verify. For factual probes, a separate operating point suppresses the prior subspace and amplifies the evidence residual. On LLaVA-1.5-7B, the full pipeline reduces CHAIRs from $59.6\%$ to $11.8\%$ (CHAIRi $14.5\!\to\!3.0$) under the 512-token long-generation protocol of OPERA~\citep{huang2024opera}, an $80\%$ relative reduction at above-base caption length, below OPERA's own $44.6$ under the same protocol. Under the 64-token protocol it reaches $7.3\%$ from $22.5\%$ (CHAIRi $6.5\!\to\!2.4$), matched to Nullu ($15.2$)~\citep{yang2025nullu} and HulluEdit ($13.0$)~\citep{lin2026hulledit}. It also cuts AMBER Hal from $20.4$ to $11.7$ (3-seed means) with mild caption shortening ($50.2 \to 47.8$ words). Re-parameterized per architecture, the same framework improves every POPE split on Qwen3-VL-8B and InternVL2-8B, where logit-level baselines are architecture-fragile.

Our contributions are fourfold. \textbf{(1) A geometric law with controls:} open-generation and factual hallucination subspaces are near-orthogonal ($79$--$86.5^\circ$) across three architectures and all probed decoder layers, with bootstrap, random-subspace, and split-half controls separating task structure from estimation noise (\S\ref{sec:geometry}). \textbf{(2) Causal dissociation:} bidirectional direction transfer fails ($22.5\%$ CHAIRs at base, $21.4$--$23.3\%$ under factual directions one way; at most one changed POPE decision in $9{,}000$ the other), and $91$--$98\%$ of the open-generation direction lies outside the factual subspace, geometrically excluding shared-intervention explanations (\S\ref{sec:transfer}). \textbf{(3) A task-aligned corollary:} \ourssg{}+CV reduces CHAIRs $59.6 \to 11.8$ on LLaVA-1.5-7B under the 512-token long-generation protocol ($80\%$ relative, above-base caption length, $1.62\times$ base wall-clock), and $22.5 \to 7.3$ under the 64-token protocol ($1.15\times$; $5.4$ with an external verifier plugged into the same pipeline), beating OPERA ($44.6$, published, same protocol), DeCo ($24.4$, matched), Nullu ($15.2$, published), and HulluEdit ($13.0$, published), with recall reported jointly at every operating point (\S\ref{sec:results}); the verifier's object knowledge is plug-in data, not architecture (ontology swap in \S\ref{sec:results}). \textbf{(4) Controls on the steering direction:} an image-disjoint re-estimation of $\mathbf{d}$ ($\cos = 0.92$) reproduces the full CHAIR effect, whereas probe-regime re-estimates are mutually stable yet orthogonal to $\mathbf{d}$ and inert on open generation; the effect tracks the estimation \emph{regime}, not the data (\S\ref{sec:disjoint}). An intervention-form ablation isolates what carries the gain (supplement).

\section{Related Work}
\label{sec:related}

\paragraph{Object hallucination and benchmarks.}
Object hallucination is a well-documented LVLM failure mode~\citep{rohrbach2018chair,li2023pope,liu2024survey,gunjal2024detecting,zhou2024analyzing}. Benchmarks probe it in two regimes. CHAIR~\citep{rohrbach2018chair} and AMBER~\citep{wang2023amber} measure \emph{open-generation} hallucination in free-form captions; POPE~\citep{li2023pope} and MME~\citep{fu2023mme} test \emph{factual} existence judgment. We show this split is not an evaluation nuisance but a geometric fact about the failure modes.

\paragraph{Decoding-time mitigation.}
VCD~\citep{leng2024vcd}, ICD~\citep{wang2024icd}, and RITUAL~\citep{woo2024ritual} contrast distorted, unconditioned, or transformed image inputs. DoLa~\citep{chuang2024dola} and DeCo~\citep{wang2025deco} contrast layer-wise logits. HALC~\citep{chen2024halc} re-encodes detector-grounded crops at $n$ extra forward passes per suspect token, and OPERA~\citep{huang2024opera} penalizes over-trust attention. All of them intervene after the representation is formed, and their gains are strongly architecture- and benchmark-dependent (\S\ref{sec:factual}). Our geometry explains why: an intervention that does not target a task-specific direction has no aligned structure to exploit.

\paragraph{Representation steering.}
ITI~\citep{li2023iti} and RepE~\citep{zou2023representation} steer concept directions. VTI~\citep{liu2025vti}, V-ITI~\citep{dong2025viti}, Nullu~\citep{yang2025nullu}, HulluEdit~\citep{lin2026hulledit}, TruthPrInt~\citep{kong2025truthprint}, DMAS~\citep{yin2026dmas}, and OSCAR~\citep{chen2026oscar} estimate and edit hallucination subspaces in LVLMs. Decoding-signal conditioning gates the intervention by attention entropy or trained precursors, as in ONLY~\citep{wan2025only}, ASCD~\citep{wang2026ascd}, KVSmooth~\citep{jiang2026kvsmooth}, ACG~\citep{jo2026acg}, EGDR~\citep{alvi2026egdr}, and HALMES~\citep{hu2026halmes}; DARE~\citep{lee2026dare} adds autoregressive-trajectory directions to teacher-forcing edits. MemVR~\citep{zou2024memvr}, RUDDER~\citep{zou2025rudder}, and EviAnchor~\citep{jia2026evianchor} re-inject image-derived evidence; our re-injection control (\S\ref{sec:forbids}) finds matched- and mismatched-image vectors indistinguishable at the decoder. These methods estimate one direction or signal and apply it across settings. Our results identify the missing control variable: which task the direction was estimated from. This single variable accounts for the observed transfer failures and decoding-budget sensitivity~\citep{bendre2026rethinking}.

\paragraph{Post-hoc correction.}
Woodpecker~\citep{yin2023woodpecker} and LURE~\citep{zhou2023lure} correct captions after generation with external detectors. MESA~\citep{zhang2026mesa}, SHARP~\citep{wu2025sharp}, PTI~\citep{zhang2026pti}, TACO~\citep{liu2026taco}, and EG-VCA~\citep{han2026egvca} improve self-correction or combine token-level attribution with correction. HAIT~\citep{zhao2026hait} is orthogonal: it mitigates hallucination at training time through hybrid adversarial iterative training, alternating hard-negative mining with re-training, at the cost of modifying the deployed weights. \ours{} occupies the complementary inference-time setting: no training data or gradient access, with all adaptation in a direction estimated from a few hundred calibration captions. \ourscv{} instead reuses the frozen LVLM as its verifier: the probe machinery that cannot steer open generation is repurposed to judge it, trading a small false-rejection rate for precision, with an optional external-detector slot (\S\ref{sec:complementarity}).
\section{Two Failure Modes: A Geometric Analysis}
\label{sec:geometry}

This section establishes our central fact. Throughout, $\mathcal{M}$ is a frozen LVLM with decoder hidden states $\mathbf{h}_t^{(\ell)} \in \mathbb{R}^d$ at layer $\ell$, position $t$.

\subsection{Subspace construction}
\label{sec:subspaces}
We construct one subspace per task. For open generation, we caption held-out images and align each object mention to the decoding step that produced it. A mention is hallucinated if it appears in neither the reference captions nor a GroundingDINO~\citep{liu2024gdino} detection. Hidden states of hallucinated-mention steps form $\mathcal{H}_{\mathrm{hall}}$; grounded ones form $\mathcal{H}_{\mathrm{corr}}$. Centering on $\boldsymbol{\mu}_{\mathrm{corr}}$ and taking the top-$k_o$ left singular vectors gives
\begin{equation}
  \mathcal{U}_{\mathrm{open}} = \mathrm{SVD}_{k_o}\!\left(\mathcal{H}_{\mathrm{hall}} - \boldsymbol{\mu}_{\mathrm{corr}}\right),
  \label{eq:uopen}
\end{equation}
with $k_o = 9$. The leading component is the steering direction $\mathbf{d}$ used by \ourssg{} (\S\ref{sec:orbit_sg}). For factual probes (``\emph{Is there a \{object\} in the image? Answer yes or no only.}''), we extract states over an image bank and, for the same questions, over a null image. The null-image states estimate a \emph{prior} subspace $\mathcal{U}_{\mathrm{prior}}$. The evidence residual after projecting it out gives
\begin{equation}
  \mathcal{U}_{\mathrm{fact}} = \mathrm{SVD}_{k_f}\!\left((\mathbf{I} - P_{\mathrm{prior}})(\mathcal{H}_{\mathrm{probe}} - \boldsymbol{\mu}_{\mathrm{prior}})\right),
  \label{eq:ufact}
\end{equation}
with $k_f = 16$. This matches the factorization at our factual operating point (\S\ref{sec:factual_op}), which suppresses $\mathcal{U}_{\mathrm{prior}}$ and amplifies the residual.

\subsection{Principal angles with controls}
\label{sec:angles}

We compute the principal angles $\theta_1 \le \cdots \le \theta_{\min(k_o,k_f)}$ between $\mathcal{U}_{\mathrm{open}}$ and $\mathcal{U}_{\mathrm{fact}}$ from the singular values of $\mathcal{U}_{\mathrm{open}}^{\top}\mathcal{U}_{\mathrm{fact}}$. Three controls accompany the measurement: a bootstrap 95\% CI over resampled estimation sets, a dimension-matched random-subspace baseline at $86.7^\circ$ against which cross-task angles are read, and within-task split-half angles that bound estimation noise for the same task subspace.

The two subspaces are nearly orthogonal. On LLaVA-1.5-7B, the mean principal angle between $\mathcal{U}_{\mathrm{open}}$ and $\mathcal{U}_{\mathrm{fact}}$ is $81.3$--$85.0^\circ$ across all fifteen probed layers, with minima of $67.2$--$78.0^\circ$. Even the most aligned pair of axes is closer to perpendicular than to shared. The controls sharpen the reading. The random floor is $86.7^\circ$, so the observed angles sit only $2$--$5^\circ$ below what arbitrary subspaces admit. Within-task split-half estimates are $26$--$35^\circ$ for $\mathcal{U}_{\mathrm{open}}$ and $34$--$43^\circ$ for $\mathcal{U}_{\mathrm{fact}}$, so each subspace is internally reproducible and the cross-task angle reflects the task boundary rather than estimation noise. The steering direction $\mathbf{d}$ places $91$--$98\%$ of its norm outside $\mathcal{U}_{\mathrm{fact}}$.

The finding holds across architectures. Qwen3-VL-8B and InternVL2-8B give mean angles of $79.0$--$86.5^\circ$ and $80.7$--$85.2^\circ$ against the same floor, with split-half up to $65^\circ$ for open and $33$--$53^\circ$ for factual. The two stronger models have \emph{less} internally stable open-generation subspaces than LLaVA, and Qwen's highest layers sit within measurement noise of the floor. Yet the cross-task angle remains above the within-task angle at every probed layer of every model, the comparison the transfer analysis of \S\ref{sec:transfer} relies on (per-layer plot in the supplement). Cross-model, the CHAIR-derived direction on LLaVA has cosine $< 0.01$ with its InternVL2 and Qwen3-VL counterparts. Each model develops its own hallucination geometry, so directions must be re-estimated per architecture.

\subsection{Bidirectional transfer failure}
\label{sec:transfer}

If the two regimes share geometry, a direction estimated from one should help the other. It does not, in either direction, on LLaVA-1.5-7B. \textbf{Factual $\to$ open generation:} importing each of three factual (existence-style) directions into CHAIR evaluation yields CHAIRs of $21.4$--$23.3\%$ (3-seed means), versus $22.5\%$ at base and $12.5\%$ with the aligned open-generation direction. The factual direction contains almost no open-generation-relevant structure to act on, exactly what a $79$--$86.5^\circ$ angle predicts. \textbf{Open generation $\to$ factual:} applying $\mathbf{d}$ to POPE at the strength that halves CHAIRs ($8\times$, same layer, same gate) flips not one of the $9{,}000$ yes/no decisions on any split (F1 $87.0/85.9/83.9$ random/popular/adversarial). The failure is not the soft gate staying shut. Forcing it fully open doubles the effective perturbation and measurably shifts the yes/no logits, yet still changes exactly one of $9{,}000$ (F1 $83.93 \to 83.96$ on adversarial). As a sanity control, \emph{reversing} the open-generation direction (gate unchanged, push sign flipped) raises CHAIRs from $21.8\%$ to $33.4\%$ at unchanged caption length and recall. The direction carries hallucination-specific structure, and its effect is sign-sensitive. This rules out generic-perturbation explanations.
\section{\ours{}: Task-Aligned Steering and Verification}
\label{sec:method}

\begin{figure*}[t]
  \centering
  \includegraphics[width=0.95\textwidth]{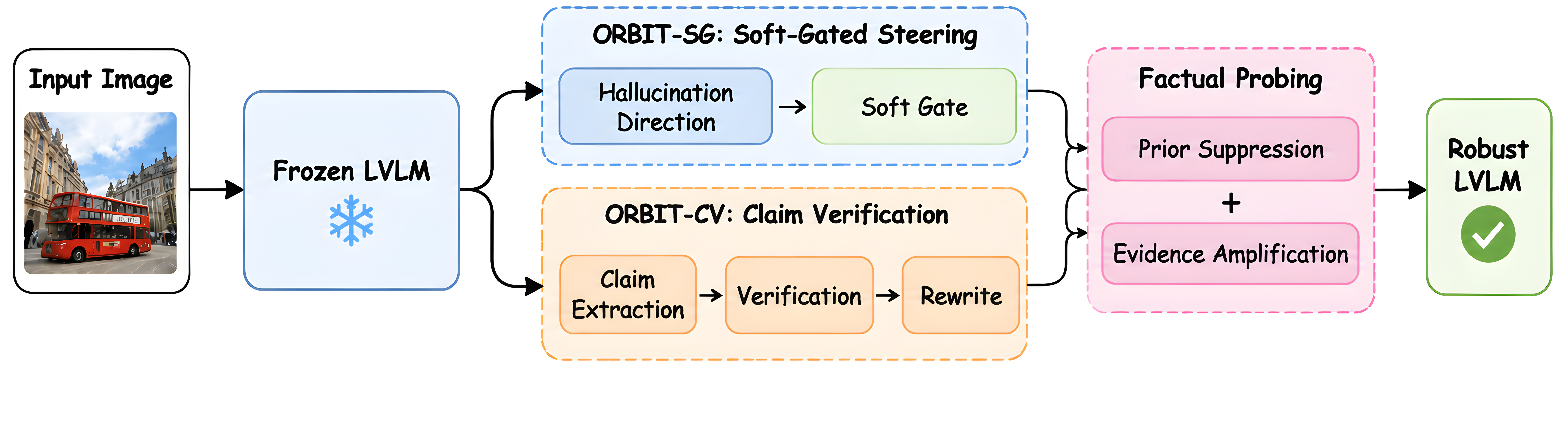}
  \caption{\ours{} overview. \ourssg{} subtracts a soft-gated component along the estimated hallucination direction during open generation; \ourscv{} verifies the steered caption's object claims with the same frozen model and surgically removes unverifiable ones; for factual probes, prior suppression and evidence amplification (Eq.~\ref{eq:factual}).}
  \label{fig:overview}
\end{figure*}

The geometry fixes the framework: one estimation machinery, two task-aligned operating points, and a precision stage for what steering cannot guarantee. All components are training-free and share the same frozen model. Figure~\ref{fig:teaser} previews the two failure modes; Figure~\ref{fig:overview} gives the overview.

\subsection{\ourssg{}: Soft-Gated Hallucination Steering}
\label{sec:orbit_sg}

\paragraph{Direction estimation.}
The steering direction is the normalized within-image matched-pair mean displacement between hallucinated and grounded object mentions,
\begin{equation}
  \mathbf{d} = \frac{\sum_i \big(\boldsymbol{\mu}^{\,i}_{\mathrm{hall}} - \boldsymbol{\mu}^{\,i}_{\mathrm{corr}}\big)}{\Big\|\sum_i \big(\boldsymbol{\mu}^{\,i}_{\mathrm{hall}} - \boldsymbol{\mu}^{\,i}_{\mathrm{corr}}\big)\Big\|},
  \label{eq:pca}
\end{equation}
where $\boldsymbol{\mu}^{\,i}_{\mathrm{hall}}$ and $\boldsymbol{\mu}^{\,i}_{\mathrm{corr}}$ are the mean \emph{token-level} decoder states at hallucinated and grounded mentions within calibration image $i$; only images contributing both classes enter. The model captions each calibration image with the test-time prompt. Each mention is labeled hallucinated or grounded against ground-truth objects and contributes the state at its own token position (\S\ref{sec:subspaces}). Pairing the means within one image cancels the image-content component \emph{exactly}: both classes share the depicted scene, caption, and prompt. Empirically, $\mathbf{d}$ coincides with the leading component of Eq.~\ref{eq:uopen} and is validated sign-sensitively in \S\ref{sec:transfer}. The pooled, per-image uncentered variant of Eq.~\ref{eq:pca} steers measurably worse ($12.9$ vs.\ $12.5$ CHAIRs; supplement).

\paragraph{Soft-gated intervention.}
At decoding step $t$ we intervene on the last-position hidden state at layer $\ell^*$. Let $p_t = \mathbf{h}_t \cdot \mathbf{d}$ be the projection. The gate
\begin{equation}
  g_t = \mathrm{clip}_{[0,1]}\!\left(\frac{\sigma\!\left(s\,(p_t - c)\right) - \tau_0}{\tau_1 - \tau_0}\right)
  \label{eq:gate}
\end{equation}
rises from $0$ to $1$ as the state becomes hallucination-typical, where $\sigma$ is the sigmoid. The offset $c = \tfrac{1}{2}(\boldsymbol{\mu}_{\mathrm{hall}} + \boldsymbol{\mu}_{\mathrm{corr}})\cdot\mathbf{d}$ is the midpoint between the mean projections of hallucinated and grounded states, with $\boldsymbol{\mu}_{\mathrm{hall}}$ and $\boldsymbol{\mu}_{\mathrm{corr}}$ the pooled class means over all calibration mentions, and $s = \pm 4 / |(\boldsymbol{\mu}_{\mathrm{hall}} - \boldsymbol{\mu}_{\mathrm{corr}})\cdot\mathbf{d}|$ rescales the projection so the sigmoid spans the between-class separation, with the sign chosen toward the hallucinated mean. The intervention is
\begin{equation}
  \tilde{\mathbf{h}}_t = \mathbf{h}_t - \alpha \, g_t \, p_t \, \mathbf{d},
  \qquad
  \hat{\mathbf{h}}_t = \tilde{\mathbf{h}}_t \,\|\mathbf{h}_t\| / \|\tilde{\mathbf{h}}_t\|,
  \label{eq:steer}
\end{equation}
with steering strength $\alpha$. The update magnitude is clamped so $\|\alpha g_t p_t \mathbf{d}\| \le \|\mathbf{h}_t\|$, which prevents destabilization where $g_t p_t$ is large. We use $\tau_0{=}0.3$ and $\tau_1{=}0.7$, and apply the hook at four layers around $\ell^*{=}26$ ($\{\ell^*{-}6,\ell^*{-}3,\ell^*,\ell^*{+}3\}$, per-layer $\alpha{=}4$). Concentrating the same total strength at one layer matches the grid's suppression ($12.0$ vs.\ $12.2$ CHAIRs) at ${\sim}3$ points lower recall, and the single-layer dose saturates across $\alpha{=}5$--$16$: the distributed grid buys coverage, not suppression. Intervening only at the last position localizes the edit to the state about to produce the next token. An intervention-form ablation (supplement) shows that no intervention form and no random direction at deployed strength reduces hallucination: the entire reduction is specific to the trained direction at this dose.

\subsection{\ourscv{}: Claim-Verify-Rewrite}
\label{sec:orbit_cv}

Steering lowers hallucination probability but cannot guarantee that every generated mention is grounded. \ourscv{} closes this gap with the second task-aligned role the geometry prescribes. The probe machinery that cannot donate a steering direction to open generation (\S\ref{sec:transfer}) is exactly what a claim verifier needs. The steered caption is parsed into object claims. For each claim the model is asked ``Is there a \{object\} in the image?'', and the answer is read under the factual operating point of Eq.~\ref{eq:factual} plus a contrastive correction weighted by the symmetric KL between image-conditioned and text-only next-token distributions, which discounts answers given without looking at the image. A claim is kept only if the corrected yes/no margin is positive. Failed claims are edited out \emph{surgically}: whole sentences containing an unverifiable claim are removed verbatim, all other text is left untouched, and a caption that would fall below three words is left unedited. The verifier is the same frozen model as the generator. It needs no external tooling or fixed object list; the claim vocabulary follows the caption. Its per-claim profile is precision-oriented, with keep-precision $96.4\%$ at $4.9\%$ false rejection among supported claims (3-seed audit, \S\ref{sec:complementarity}). The editor is verifier-agnostic: the same surgical rule accepts an open-vocabulary detector in place of self-verification (OWLv2 plug-in: keep-precision $96.9\%$, false rejection $8.3\%$, removes $52.9\%$ of residual hallucinated claims outright, ${\sim}0.2$--$0.6$\,s per image; \S\ref{sec:complementarity}).

\paragraph{Factual operating point.}
\label{sec:factual_op}
For binary existence probes we use the subspace decomposition of Eq.~\ref{eq:ufact}. With the prior mean $\boldsymbol{\mu}_{\mathrm{prior}}$ and orthonormal bases $U_{\mathrm{prior}}, U_{\mathrm{evid}}$ estimated offline, the last-position state is edited as
\begin{equation}
\begin{aligned}
  \mathbf{x}_0 &= \mathbf{h}_t - \boldsymbol{\mu}_{\mathrm{prior}}, \qquad
  \mathbf{r} = \mathbf{x}_0 - U_{\mathrm{prior}} U_{\mathrm{prior}}^{\top} \mathbf{x}_0,\\
  \hat{\mathbf{h}}_t &= \mathbf{h}_t - \alpha\, U_{\mathrm{prior}} U_{\mathrm{prior}}^{\top} \mathbf{x}_0
  + \beta\, U_{\mathrm{evid}} U_{\mathrm{evid}}^{\top} \mathbf{r},
\end{aligned}
\label{eq:factual}
\end{equation}
with the same norm clamp and restoration as Eq.~\ref{eq:steer}. The prior component is suppressed and the evidence residual amplified. This operating point backs all POPE/MME rows in Table~\ref{tab:factual_backbone}. \S\ref{sec:transfer} deliberately applies the \emph{open-generation} direction to POPE instead, and fails, as the geometry predicts.
\section{Experiments}
\label{sec:experiments}

\paragraph{Models, benchmarks, baselines.}
We evaluate \textbf{LLaVA-1.5-7B}~\citep{liu2024improved} as the primary model, plus \textbf{Qwen3-VL-8B} and \textbf{InternVL2-8B}~\citep{chen2024internvl}. Benchmarks cover \textbf{CHAIR}~\citep{rohrbach2018chair} on 500 COCO~\citep{lin2014microsoft} images over 3 seeds, \textbf{AMBER}~\citep{wang2023amber} on 1004 images over 3 seeds, \textbf{POPE}~\citep{li2023pope} across random, popular, and adversarial splits, and \textbf{MME}~\citep{fu2023mme}. Cross-domain captioning uses NoCaps~\citep{agrawal2019nocaps} and Flickr30k~\citep{young2014flickr}. Open-generation captions use $T{=}0.05$, top-$p{=}1.0$, and the prompt ``Please describe this image in detail.'' Table~\ref{tab:chair_main} follows the 512-token long-generation protocol of OPERA~\citep{huang2024opera}, under which OPERA reports Greedy, Nucleus, Beam, DoLa, and OPERA baselines. The geometric transfer and disjoint-estimation analyses use the 64-token protocol matched to Nullu~\citep{yang2025nullu} and HulluEdit~\citep{lin2026hulledit}. Their full comparison set, comprising matched-protocol local runs of VCD~\citep{leng2024vcd}, DoLa~\citep{chuang2024dola}, DeCo~\citep{wang2025deco}, both local Nullu reproduction variants, and our inline-verification and external-verifier variants, appears in Table~\ref{tab:chair_main64}.

\paragraph{Direction-estimation hygiene.}
Directions are estimated in the task regime they will be used in, from ground-truth-labeled calibration data, with no gradient training. LLaVA's $\mathbf{d}$ comes from free-generation captions with CHAIR-style labels. Because the archived estimation set partially overlaps the CHAIR evaluation split, \S\ref{sec:disjoint} reports an image-disjoint re-estimation with $\cos = 0.92$ that reproduces the full effect. InternVL2's direction uses a disjoint NoCaps holdout. Qwen3-VL's estimation images overlap none of its evaluation sets. Cross-domain rows apply the COCO-estimated direction unchanged.

\begin{table}[t]
  \centering
  \footnotesize
  \setlength{\tabcolsep}{1pt}
  \begin{tabular}{l ccc c c}
    \toprule
    Method & CHAIRs$\downarrow$ & CHAIRi$\downarrow$ & Rec$\uparrow$ & Len & $\times$ \\
    \midrule
    Greedy (pub.)                  & 45.0 & 14.7 & 83.4$^\ddagger$ & 87.1$^\ddagger$ & --- \\
    Nucleus (pub.)                 & 48.8 & 14.2 & --- & --- & --- \\
    Beam (pub.)                    & 48.8 & 13.9 & 83.4$^\ddagger$ & 86.3$^\ddagger$ & --- \\
    DoLa (pub.)                    & 47.8 & 13.8 & --- & --- & --- \\
    OPERA (pub.)                   & 44.6 & 12.8 & 83.4$^\ddagger$ & 83.6$^\ddagger$ & --- \\
    \midrule
    Base                           & 59.6 & 14.5 & 77.8 & 96.8 & 1.00 \\
    \ourssg{}                      & \underline{23.4} & \underline{6.4} & 63.8 & 110.1 & 1.31 \\
    \ours{} (SG+CV)                & \textbf{11.8} & \textbf{3.0} & 58.3 & 99.6 & 1.62 \\
    \bottomrule
  \end{tabular}
  \caption{Open-generation results on LLaVA-1.5-7B (CHAIR, 500 COCO images, single seed) under OPERA's 512-token long-generation protocol~\citep{huang2024opera}: ``Please describe this image in detail.,'' $T{=}0.05$, top-$p{=}1.0$. All local rows share one generation-and-scoring pipeline (intermediate checkpoints vary by $<1.5$ CHAIRs). ``(pub.)'' rows are OPERA's reported numbers on their own random 500-image sample and CHAIR implementation, so cross-paper levels carry sample noise; ``---'' marks unreported metrics. $\ddagger$Rec/Len computed by us from the OPERA-released captions, on which our scorer reproduces their CHAIRs within $0.6$ (Nucleus and DoLa outputs are not released, and $\times$ is wall-clock, so neither is derivable); relative reductions are within-pipeline. Rec: ground-truth object recall, read jointly with hallucination. $\times$: single-GPU wall-clock ratio to base. Bold marks the column best, underline the second best. 64-token comparisons (Nullu, HulluEdit, VCD, DoLa, DeCo, HALC, DARE, EGVCA) and verification variants are in Table~\ref{tab:chair_main64}.}
  \label{tab:chair_main}
\end{table}

\subsection{Open-generation results}
\label{sec:results}

Table~\ref{tab:chair_main} reports the main comparison under the long-generation regime where open-ended hallucination is most severe. The published decoding baselines all sit at or above $44.6$ CHAIRs, with OPERA's reported $44.6/12.8$ the strongest~\citep{huang2024opera}. Our base is far worse: freed from a short token budget, the base rate nearly triples relative to the 64-token protocol, $59.6$ vs.\ $22.5$ CHAIRs (Table~\ref{tab:chair_main64}). A 512-token ceiling lets the object prior run to completion, and $9.2$ mentioned objects per caption carry a $59.6\%$ sentence-level hallucination rate. \ourssg{} alone removes $61\%$ of that, reaching \textbf{23.4} CHAIRs and cutting CHAIRi from $14.5$ to $6.4$. The steered captions are longer than base, $110.1$ vs.\ $96.8$ words, so the reduction is not truncation. \ourscv{} on top reaches \textbf{11.8} CHAIRs and \textbf{3.0} CHAIRi, an \textbf{80.2\%} relative reduction at $58.3\%$ recall, again with no shortening at $99.6$ words. The pipeline thus sits $32.8$ points below the strongest published decoding-time method. This cross-paper comparison carries sample noise, since their random 500-image set and CHAIR implementation differ and our base reads higher than their Nucleus row. We therefore anchor claims on the within-pipeline relative reduction. The cost structure is unchanged by the longer budget. Steering adds $31\%$ decode time and verification adds $0.8$\,s per caption, for $1.62\times$ end-to-end, still below VCD's $2.00\times$ and HALC's ${\sim}2.4\times$. The short-generation regime tells the complementary story. Under the 64-token protocol matched to Nullu and HulluEdit, the same pipeline reaches \textbf{7.3} CHAIRs and $2.4$ CHAIRi (3-seed mean), below Nullu at $15.2$ and HulluEdit at $13.0$. Matched-protocol local runs of VCD, DoLa, and DeCo, both Nullu reproduction variants, a $1000$-image replication, and the verification variants at $7.5$ and $5.4$ CHAIRs appear in Table~\ref{tab:chair_main64}.

Verification can also act inside decoding. \ours{}$^{I}$ (check-then-speak) keeps the steering hook but replaces post-hoc editing with an inline veto. At the first token of each object word, a six-token greedy lookahead of the incipient claim is posed to the same frozen-model existence probe, and failed claims are masked and resampled. At the short-generation operating point this reaches $7.5$ CHAIRs at recall $52.4$ and $49.5$ words, identical to steering alone (the post-hoc pipeline retains $93\%$ of base length). Post-hoc verification can only shrink, while check-then-speak swaps the word before it is emitted. Its residual hallucinations are, by construction, largely the claims its own probe confirms, the schema-prior failures of \S\ref{sec:analysis}. Accordingly, a HALC-style candidate-scan upgrade~\citep{chen2024halc} does not help: every object-word branch fails the probe identically.

On AMBER (1004 generative images, 3-seed means), the pipeline cuts Hal from $20.4$ to \textbf{11.7} and CHAIR from $4.9$ to $3.2$, cognitive score $1.7 \to 0.67$, at $50.2 \to 47.8$ words; steering alone reaches Hal $15.6$, verification-only $13.3$; VCD raises Hal to $25.7$ and DoLa to $23.1$. A full-context verification variant trades coverage for precision, at Hal $10.5$, CHAIR $2.9$, Cog $0.67$, and length $44.9$. We report the surgical variant everywhere for consistency, with no per-benchmark cherry-picking. The internal verifier of steered drafts at $10.5$ already matches the external OWLv2 plug-in at $10.5$. Self-verification is not the weaker option. The external verifier's query vocabulary is, however, data rather than architecture. swapping nothing but the query set, AMBER's own entity ontology for COCO's 80-class synonyms, halves Hal from $10.5$ to $5.9$ at a coverage and length cost (Cover $43.7 \to 36.0$, $45.9 \to 37.8$ words); composed with the conservative edit it reaches Hal $3.8$, CHAIR $1.5$, Cog $0.23$, with terse node-list captions (supplement). We headline the COCO-vocabulary number, which uses no benchmark-specific knowledge. Moving the ontology-swapped verification into decoding reaches Hal $9.0$ at Cover $41.2$ with no shortening ($49.7$ vs.\ base $50.2$ words): the zero-deletion operating point.

We report ground-truth recall alongside CHAIRs at every operating point: base $77.8$, \ourssg{} $63.8$, full pipeline $58.3$. This is a $19.5$pp coverage cost for an $80.2\%$ relative hallucination reduction, split between steering at $77.8 \to 63.8$ and verification at $63.8 \to 58.3$. The verification variants span the rest of the short-generation frontier: check-then-speak at $7.5$ CHAIRs and recall $52.4$, full-context internal at $7.7$ and $52.3$, external-verifier at $5.4$ and $49.5$ (supplement). We report all operating points, since the coverage--precision trade-off is where training-free methods actually live.

\begin{table*}[t]
  \centering
  \footnotesize
  \setlength{\tabcolsep}{5pt}
  \begin{tabular}{l ccc c ccc c ccc c}
    \toprule
    \multirow{3}{*}{Method}
      & \multicolumn{4}{c}{\textbf{LLaVA-1.5-7B}}
      & \multicolumn{4}{c}{\textbf{Qwen3-VL-8B}}
      & \multicolumn{4}{c}{\textbf{InternVL2-8B}} \\
    \cmidrule(lr){2-5} \cmidrule(lr){6-9} \cmidrule(lr){10-13}
      & \multicolumn{3}{c}{POPE F1$\uparrow$} & \multirow{2}{*}{MME$\uparrow$}
      & \multicolumn{3}{c}{POPE F1$\uparrow$} & \multirow{2}{*}{MME$\uparrow$}
      & \multicolumn{3}{c}{POPE F1$\uparrow$} & \multirow{2}{*}{MME$\uparrow$} \\
    \cmidrule(lr){2-4} \cmidrule(lr){6-8} \cmidrule(lr){10-12}
      & Rnd. & Pop. & Adv. & & Rnd. & Pop. & Adv. & & Rnd. & Pop. & Adv. & \\
    \midrule
    Base           & 86.9 & 85.9 & 83.7 & 1785.4 & 90.6 & 88.0 & 86.4 & 2364.0 & 85.5 & 84.6 & 84.0 & 2168.8 \\
    VCD            & 86.1 & 84.9 & 83.2 & \textbf{1793.5} & 90.5 & 87.9 & 86.0 & 2358.2 & 85.7 & 84.4 & 83.7 & 2157.0 \\
    DoLa$^\dagger$ & 86.9 & 85.8 & 83.6 & 1785.5 & 82.0 & 79.8 & 78.8 & 1290.7 & \multicolumn{4}{c}{---}  \\
    DeCo           & \textbf{90.2} & \textbf{88.2} & 83.7 & 1663.2 & \textbf{92.6} & \textbf{88.9} & 86.6 & 2323.3 & \textbf{90.0} & \textbf{88.4} & \textbf{87.0} & \textbf{2188.7} \\
    \ours{}$^*$    & \underline{89.5} & \underline{87.7} & \textbf{84.3} & 1778.7 & \underline{92.2} & \underline{88.8} & \textbf{86.7} & \textbf{2368.8} & \underline{88.2} & \underline{87.0} & \underline{85.9} & \underline{2178.8} \\
    \bottomrule
  \end{tabular}
  \caption{Factual benchmarks across architectures: per-split POPE F1 and MME total (official acc$+$accrual scoring, maximum $2800$). Bold = per-column best; underlined \ours{} values improve over base. $^\dagger$DoLa runs on LLaVA-1.5 and Qwen3-VL only; it tracks base on LLaVA but degrades every Qwen3-VL split and collapses its MME. $^*$\ours{} uses the task-aligned factual operating point (Eq.~\ref{eq:factual}); on MME a question-form gate steers only bare-object existence-form questions (\S\ref{sec:factual}).}
  \label{tab:factual_backbone}
\end{table*}
\subsection{Factual results across architectures}
\label{sec:factual}

Table~\ref{tab:factual_backbone} reports POPE and MME under the factual operating point. \ours{} improves every POPE split over base on all three architectures (F1: LLaVA $+2.6/+1.8/+0.6$, Qwen3-VL $+1.6/+0.8/+0.3$, InternVL2 $+2.7/+2.4/+1.9$). On MME, \ours{} is deployed with a question-form gate: steering applies only to bare-object existence-form questions, the template the factual direction was estimated on and the POPE question family; attribute, quantity, spatial, and open-form questions run at base. The gate follows the estimation regime, not MME. With the gate, total MME decreases for LLaVA and increases for Qwen3-VL and InternVL2 ($-6.7$ LLaVA, $+4.8$ Qwen3-VL, $+10.0$ InternVL2; LLaVA's residual is the existence category itself, at a base of $190.0$ out of $200$), and Qwen3-VL posts the best MME score in the table. Applied unconditionally, the same operating point swings model-dependently (LLaVA $-140.5$). In the per-category decomposition outside the estimation regime, the sign of the effect varies by model (count $-50.0$/$-20.0$/$-3.3$, position $-35.0$/$+13.3$/$-10.0$), exactly what acting on unaligned structure produces, and InternVL2's unconditional $+37.9$ bundles such regime-mismatch gains, which the gate drops by construction. The regime cannot be detected online either: answer-position states of existence- and attribute-form questions are statistically indistinguishable in prior and evidence-residual energy ($0.61$ vs.\ $0.59$). The question's \emph{form} announces the regime; the form gate is the deployment consequence. DeCo wins the random and popular splits on all three models but loses $122.2$ MME on LLaVA and $40.7$ on Qwen3-VL; its InternVL2 MME ($+19.9$) is the only place a method beats our gated MME while also winning POPE splits. VCD's $+8.1$ LLaVA MME is above our gated total but wins no POPE split; DoLa degrades every Qwen3-VL split and collapses its MME by $1073$. This is the robustness hierarchy our geometry predicts: logit-level interventions depend on architecture-specific layer statistics, whereas representation steering needs only per-model direction re-estimation and is stable once fitted.

\paragraph{Cross-model, cross-domain generalization.}
\label{sec:crossmodel}
On out-of-domain captioning, the COCO-estimated directions transfer unchanged. \ourssg{} reduces the hallucinated-mention rate in all six cells across the three architectures (LLaVA Flickr30k $6.6 \to 4.8$, NoCaps $7.6 \to 5.6$; 500 images, 3-seed means; ground truth: reference captions $\cup$ GroundingDINO detections, full table in the supplement), and SG+CV brings three cells to \textbf{0.0} and all others below $3.6$ (Qwen3-VL/InternVL2 rows use the single-layer variant at $\ell^*$ on 80 held-out images, a conservative bound). Residuals track the base model's prior strength (\S\ref{sec:residual}).

\subsection{Analysis}
\label{sec:analysis}

\paragraph{Event-level complementarity.}
\label{sec:venn}
The two stages remove disjoint sets of hallucination events on CHAIR (3-seed aggregate; events are object mentions unsupported by ground truth). Of $421$ base events, steering alone eliminates $271$ ($64.4\%$); of the $150$ survivors, verification removes $64$ ($42.7\%$), so $86$ events ($20.4\%$) escape the full pipeline. Steering introduces $56$ new events, of which verification clears $29$. Verification itself introduces hallucinated content in exactly zero cases; its rewrite only deletes. The stages are complementary in a precise sense: steering handles the bulk with $<1\%$ overhead, and verification is a strictly-deleting safety net whose contribution is bounded by what it removes, never by what it adds.

\paragraph{Disjoint re-estimation control.}
\label{sec:disjoint}
Disjoint re-estimation leaves the direction intact. Because the estimation bank could overlap the CHAIR evaluation images, we re-estimated $\mathbf{d}$ with the identical recipe using only the bank's held-out test split: $180$ images disjoint from both the $717$ estimation images of the deployed direction and the $500$ evaluation images. The re-estimated direction has $\cos(\mathbf{d}_{\mathrm{disj}}, \mathbf{d}) = 0.92$, and steering with it yields CHAIRs $12.5$ versus $22.5$ at base and $12.5$ for the deployed $\mathbf{d}$ (3-seed means, same protocol). Disjoint estimation loses nothing; the effect is not an artifact of image overlap or draw.

What \emph{does} break re-estimation is changing the estimation \emph{regime}. Re-estimating $\mathbf{d}$ from binary existence probes instead of free-generation captions, varying image overlap, ground-truth vs.\ detector labels, and three absent-object distributions (six arms, supplement), yields a family that is internally stable (pairwise cosine $\geq 0.98$) yet sits at cosine $0.03$--$0.06$ to $\mathbf{d}$ and is inert for open generation. The estimation regime, not the images or labels, determines the direction.

\paragraph{What the geometry forbids.}
\label{sec:forbids}
Interventions that borrow signals from the \emph{other} regime fail; this is the falsification test of the geometry. Five families do, four monotonically in dose. \emph{(i) Prior unmixing is inert.} Projecting the probe-regime prior subspace out of open-generation states leaves CHAIRs at $21.0$--$23.8$ across a $3\times$ dose range, $\approx$ base, while the open-regime direction at the same locus reaches $12.0$; combining unmixing with the steering hook only subtracts from it, and a graded gate only slides along the same precision--recall frontier. \emph{(ii) The conditioning signal is not interchangeable.} Replacing the gate's content-conditioned probe geometry with an online attention-entropy signal destroys the effect: an entropy gate at the same strength leaves CHAIRs $\approx$ base, entropy-modulated strength is catastrophically worse ($32.4$--$54.8$), and halving strength at high-entropy steps loses $80\%$ of the effect. Transplanting EGDR's entropy-threshold displacement~\citep{alvi2026egdr} is dose-monotonically harmful ($12.0 \to 16.8$): the content-calibrated threshold is already correctly placed (a transfer into a content-calibrated gate, not EGDR's own setting). The load-bearing component of \ourssg{} is the content-conditioned probe geometry, the same signal the verifier reads. Three further families fail. \emph{(iii)} The residual events the hook misses are separable along a second direction (AUC $0.77$) but not steerable along it. \emph{(iv)} Re-injecting the image's own prefill visual state, matched or mismatched, performs identically and worse than the hook alone. \emph{(v)} Supervised estimation, a logistic head on disjoint labeled decision states, separates them better than the statistical direction (AUC $0.87$ vs.\ $0.78$) yet steers far worse ($15.4$--$15.5$ vs.\ $12.9$ for the pooled class-mean direction; the deployed within-image matched-pair estimator is stronger still, $12.5$; same-substrate pooled re-estimate: $13.1$). Separability is not controllability. Full dose--response curves for all five families are in the supplement; together they close the falsification perimeter, since no signal improves the aligned operating point.

\paragraph{Steering configuration.}
Dose--response at a single layer saturates immediately: $\alpha \in \{5,8,12,16\}$ all land between $11.0$ and $12.0$ CHAIRs at recall ${\sim}53$ (single seed). Tightening the update clamp to $0.8\|\mathbf{h}_t\|$ shifts CHAIRs within noise ($10.8$ vs.\ $12.0$ at $\alpha{=}8$); norm restoration is near-neutral on CHAIRs ($12.0$ vs.\ $12.2$ without) and retained for fluency. Caption length stays near $50$ words throughout, so gains are not truncation.

\paragraph{Complementarity and cost.}
\label{sec:complementarity}
SG+CV rejects fewer claims than CV-only ($7.4\%$ vs $8.7\%$) because steering already removes many hallucination-prone mentions, and is consequently cheaper: \ours{} totals $1.15\times$ base wall-clock versus $1.16\times$ for CV alone, steering adding about $1\%$ (AMBER, 3-seed means).

\paragraph{Residual errors.}
\label{sec:residual}
Post-pipeline residuals are dominated by strong co-occurrence priors. \emph{Dining table} ($14$ of $86$ residual events over 3 seeds) and \emph{sink} ($12$) lead, both kitchen and tabletop schemas, followed by a broad tail (\emph{hot dog}, \emph{bed}, \emph{oven}). The contexts of these spurious mentions are rich in the mention's high-frequency COCO companions: the model completes a scene schema rather than inventing at random, and the same schema steers the verifier's probes toward confirmation. Co-occurrence disentanglement in both generator and verifier marks the path to a lower error floor.

\section{Conclusion}
\label{sec:conclusion}

The two regimes in which LVLMs hallucinate objects, open generation and factual probing, occupy near-orthogonal subspaces of hidden-state space, and the separation is causal: transfer fails bidirectionally, and $91$--$98\%$ of the open-generation direction lies outside the factual subspace. On this geometry, task-aligned steering plus conservative verification reduces CHAIRs $59.6\% \to 11.8\%$ on LLaVA-1.5-7B under the 512-token long-generation protocol ($22.5\% \to 7.3\%$ under the 64-token protocol), removes $79.6\%$ of base hallucination events ($73\%$ net, short-generation accounting), and transfers across three architectures and two out-of-domain datasets, all at $1.62\times$ base wall-clock ($1.15\times$ short-generation) with one frozen model. The broader lesson is that \emph{which task a direction was estimated from} is a first-order design variable. Under matched protocols, \ours{} outperforms every published decoding-time mitigation of object hallucination.

\paragraph{Limitations.}
We target object hallucination; attribute, relational, and counting errors may have different geometry. \ourscv{} is a precision-oriented filter, not an oracle: it falsely rejects $4.9\%$ of supported claims, inherits schema-consistent biases (dining table), and adds ${\sim}16\%$ latency. Directions must be re-estimated per architecture from a few hundred disjoint images (\S\ref{sec:disjoint}); why the regimes induce distinct subspaces remains open.

\paragraph*{LLM Usage Statement.}
We used GPT (OpenAI) for language polishing throughout the manuscript, including grammar correction, rephrasing, and improvements to clarity and readability. The authors reviewed and edited the resulting text and take full responsibility for the final content.

{\small
\bibliographystyle{ieeenat_fullname}
\bibliography{references}
}

\newgeometry{margin=0.75in}
\onecolumn
\appendix
\setlength{\emergencystretch}{3em}
\setcounter{table}{0}
\setcounter{figure}{0}
\renewcommand{\thetable}{S\arabic{table}}
\renewcommand{\thefigure}{S\arabic{figure}}
\renewcommand{\theHtable}{appendix.\arabic{table}}
\renewcommand{\theHfigure}{appendix.\arabic{figure}}
\section*{Appendix}

\section{\ours{} method overview}
\label{supp:overview}
The method overview appears in Figure~\ref{fig:overview}; the sections below record the construction and analysis details that support it.

\section{Readout invariance of the probe signal}
\label{supp:readout}
The internal verifier's keep/drop decision could in principle be computed from any quantity that the probe forward pass already produces: the contrast-corrected yes/no logit margin, the raw margin, the image-vs-text-only KL, or the relative energies of the state along the prior and evidence subspaces. On 3{,}551 labeled claims from steered drafts (image-disjoint dev/test split), every geometric readout \emph{collapses to the same ROC}. The evidence-residual energy at layer $\ell^{*}$ reaches AUC $0.906$ against ground-truth support, statistically identical to the logit margin (AUC $0.908$); the raw margin reaches $0.909$, and blends of margin and subspace energy never exceed the best single readout (catch $\le 34.3\%$ at FRR $\le 6\%$ on test, vs.\ $35.4\%$ for margin$>0$). Dev-tuned calibrated thresholds buy nothing on test: the margin threshold's $48.6\%$ dev catch collapses to $35.4\%$ on test, exactly the uncalibrated rule's catch. The verification signal is a property of the states, not of the readout. This is the probe-regime mirror of the steering result: just as the open-generation direction survives re-estimation and re-normalization (disjoint-analysis section of the main paper), the probe signal is invariant across readout families, and margin, energy, and calibrated combinations all measure one underlying quantity. The paper's operating point (uncalibrated margin$>0$) is thus not a tuned choice among readouts but a canonical one: with no free threshold, there is nothing to overfit and nothing for an adversary to attack.

The same invariance holds across \emph{question phrasings}. Re-probing all $1{,}165$ object claims in the seed-$0$ steered drafts with four paraphrased verification templates (\emph{``Is there a \{o\} in the image?''}, \emph{``Does the image contain a \{o\}?''}, \emph{``Looking at the picture, is a \{o\} present?''}, \emph{``Can you see a \{o\} in this photo?''}) yields a unanimous keep/drop decision on $97.7\%$ of claims, with $2$--$2$ splits on $0.6\%$; the template used in the paper reproduces the deployed decisions exactly. Ensembling over phrasings therefore buys nothing: the strictest rule (keep a claim only if all four templates confirm it) moves CHAIRs from $6.2$ to $5.6$, within seed noise, while majority and mean-margin rules land between $5.8$ and $6.6$. This localizes the pipeline's residual error: the schema-prior hallucinations the probe fails to catch (e.g.\ scene-typical co-occurrences) are confirmed identically under every phrasing, so they are a property of the states, not of the prompt, and prompt-level ensembling cannot attack a geometry-level miss.

\section{Intervention-form ablation}
\label{supp:eq2ablation}
Table~\ref{tab:eq2} decomposes the soft-gated subtraction (single seed, base $22.0$; single-layer arms at layer 26 with the deployed gate calibration; the final row is the deployed four-layer pipeline). No intervention form moves the needle. Exact projection $\mathbf{h} - (\mathbf{h}{\cdot}\mathbf{d})\,\mathbf{d}$ gives $21.2$, the gated projection $20.4$, the full norm-restored form at $\alpha{=}1$ $21.0$, and constant-magnitude gated subtraction $22.4$; every single-layer variant lands between $20.4$ and $22.4$. A norm-matched \emph{random} direction under the identical gate, clamp, and deployed strength also gives $21.2$. The machinery itself suppresses nothing, and we report that null rather than bury it: there is no generic perturbation-based decoding effect to fall back on. The entire reduction is specific to the trained direction at the deployed dose: the same form along $\mathbf{d}$ across four layers at $\alpha{=}4$ reaches $12.2$. No arm shortens its way to fewer objects.

\begin{table}[t]
\centering
\small
\setlength{\tabcolsep}{2.5pt}
\begin{tabular}{lcccc}
\toprule
Arm & CHAIRs$\downarrow$ & CHAIRi$\downarrow$ & Rec$\uparrow$ & Len \\
\midrule
Base & 22.0 & 6.50 & 59.0 & 49.8 \\
Projection (no gate) & 21.2 & 6.18 & 59.7 & 49.7 \\
Gated projection, $\alpha{=}1$ & 20.4 & 6.29 & 60.0 & 49.7 \\
Full form (Eq.~\ref{eq:steer}), $\alpha{=}1$ & 21.0 & 5.95 & 60.6 & 49.6 \\
Constant-magnitude & 22.4 & 6.42 & 60.8 & 49.7 \\
Random dir., deployed form & 21.2 & 5.89 & 60.1 & 49.6 \\
Deployed (4 layers, $\alpha{=}4$) & \textbf{12.2} & \textbf{3.81} & 55.7 & 49.6 \\
\bottomrule
\end{tabular}
\caption{Intervention-form ablation on LLaVA-1.5-7B CHAIR (single seed, 500 images, 64-token protocol, one run per arm; single-layer arms at layer 26). No intervention form at $\alpha{=}1$ and no random direction at deployed strength reduces hallucination; the reduction is specific to the trained direction at the deployed dose.}
\label{tab:eq2}
\end{table}

\section{Probe-regime re-estimation: the six arms}
\label{supp:disjarms}
The main text states that re-estimating $\mathbf{d}$ from binary existence probes (a pair-mean difference over POPE-style question pairs instead of generation-time token labeling) yields a family of directions that is internally stable yet orthogonal to the deployed $\mathbf{d}$ and inert for open generation. The family has six arms (single seed, 500 images, 64-token protocol; same-run base $21.8$), varying image overlap, label source, and the distribution from which absent objects are drawn:

\begin{itemize}
\item[(i)] \emph{Image-disjoint, ground-truth labels, POPE-popular absent objects} (same domain and question template as the estimation bank, zero image overlap): CHAIRs $21.0$.
\item[(ii)] \emph{Out-of-domain, detector labels}: $200$ NoCaps images with GroundingDINO labels in place of ground truth, gate re-calibrated on COCO: CHAIRs $21.8$.
\item[(iii)] \emph{Uniform absent objects}: row construction varied, image overlap held fixed: CHAIRs $22.2$.
\item[(iv)] \emph{Bank-marginal absent objects}: absent objects drawn from the estimation bank's own marginal absent-object distribution (car $16\%$, dining table $14\%$, chair $10\%$). The marginal is matched, the conditioning is not: CHAIRs $23.6$, $\cos(\mathbf{d}_{\mathrm{disj}}, \mathbf{d}) = 0.002$.
\item[(v)] \emph{POPE-adversarial absent objects}: $250$ disjoint images, nine present (ground-truth) and nine absent objects per image, the absent drawn from the top co-occurrences of the image's ground-truth objects, the most adversarial prior for a caption-completing model: CHAIRs $22.8$.
\item[(vi)] \emph{Exact-replica control}: the probe-regime code run unchanged on the original estimation bank's own rows, the one setting where the deployed direction's data are used: $\cos = 0.004$ to $\mathbf{d}$. The pair-mean recipe is a different estimator, not a noisy version of the token-level recipe.
\end{itemize}

Across arms, the fresh pair-mean estimates agree with one another at cosine $\geq 0.98$ (e.g.\ $\cos(\mathbf{d}_{\mathrm{cocodisj}}, \mathbf{d}_{\mathrm{nocaps}}) = 0.99$) while each sits at $|\cos| \le 0.021$ to the deployed $\mathbf{d}$, and every arm is inert for open generation ($21.0$--$23.6$ versus base). The token-level recipe re-estimated on fully disjoint images, by contrast, recovers $\cos = 0.92$ and the full CHAIR effect (main text, disjoint-analysis section). The estimation \emph{regime}, not the images, the labels, or the object statistics, determines the direction.

\section{Within-image pairing: the estimator's load-bearing ingredient}
\label{supp:estimator}
The deployed direction (Eq.~\ref{eq:pca}) differences the hallucinated- and grounded-mention means \emph{within each calibration image} before pooling across images. The natural pooled variant differences the global class means over the same mentions: the class-mean estimator applied at the mention level, with no per-image centering. Both are training-free and share calibration data, labels, steered layers, and gate calibration; only the centering differs. Steering with the pooled direction yields $12.9$ CHAIRs (3-seed mean, protocol of Table~\ref{tab:chair_main64}), and a pooled re-estimate on a disjoint $900$-image substrate $13.1$, versus $12.5$ for the deployed within-image estimator; discriminative objectives on the same substrate reach $15.4$--$16.5$ (\S\ref{supp:forbids34}, family~(v)). The ordering is the paper's estimator hierarchy in miniature: within-image pairing removes \emph{exactly} the component shared by both mention classes (the depicted scene, the caption context, the prompt), leaving the hallucination-specific displacement, while the pooled variant carries that shared component as noise along the very direction it steers with.

\section{Per-layer principal angles}
\label{supp:angles}
\begin{figure}[h]
  \centering
  \includegraphics[width=0.75\linewidth]{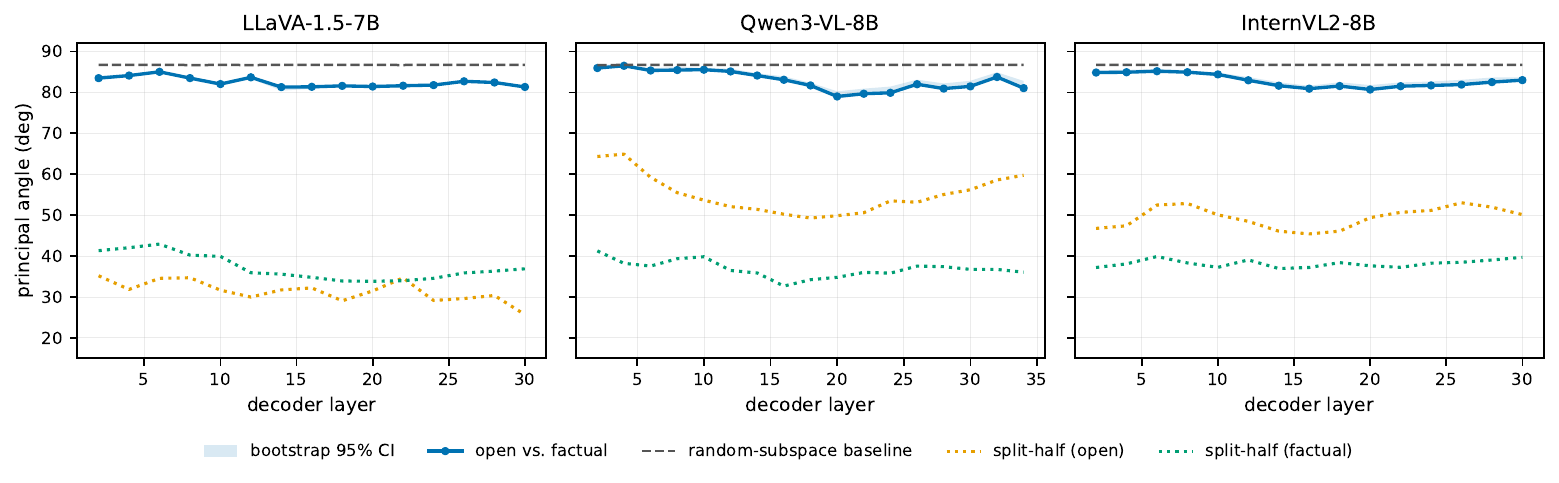}
  \caption{\textbf{Per-layer principal angles between $\mathcal{U}_{\mathrm{open}}$ and $\mathcal{U}_{\mathrm{fact}}$, three architectures.} Solid: mean angle (bootstrap 95\% CI); dashed gray: random-subspace floor ($86.7^\circ$); dotted: within-task split-half angles. Cross-task sits far above within-task at every layer, a few degrees below the random floor.}
  \label{fig:cosine_heatmap}
\end{figure}

\section{What the geometry forbids: five failed families}
\label{supp:forbids34}
\emph{(i) Prior unmixing is inert.} Projecting the probe-regime prior subspace out of open-generation states at every step ($\hat{\mathbf{h}}_t = \mathbf{h}_t - \lambda\, U_{\mathrm{prior}} U_{\mathrm{prior}}^{\top} (\mathbf{h}_t - \boldsymbol{\mu}_{\mathrm{prior}})$ at layer $\ell^{*}$) leaves CHAIRs at $21.0$--$23.8$ across $\lambda \in \{0.3, 0.6, 1.0\}$, indistinguishable from base ($22.5$), while the open-regime direction at the same locus reaches $12.0$: the subspaces that separate probe states do not intersect the trajectories open generation visits. Combining unmixing with the steering hook only subtracts from it ($13.8$--$14.0$), and grading the gate's strength continuously ($g_t = p_t^{\kappa}$) only slides along the same precision--recall frontier ($11.6$ at recall $0.50$ vs.\ $12.0$ at $0.56$).

\emph{(ii) The conditioning signal is not interchangeable.} Replacing the steering gate's content-conditioned probe geometry with an online attention-entropy signal destroys the effect: an entropy gate leaves CHAIRs at $22.2$ at the same strength and $22.4$ at doubled strength, both $\approx$ base, and modulating strength by entropy $z$-score is catastrophically worse ($32.4$--$54.8$). Halving strength at high-entropy steps ($20.0$) loses $80\%$ of the effect: the benefit is \emph{concentrated} at those fragile steps, where the content-geometry gate already applies full strength. Transplanting EGDR's mechanism, displacing the gate's threshold by the previous step's entropy $z$-score, is dose-monotonically harmful ($12.0 \to 14.8 \to 16.8$ at $\gamma = 0/0.5/1$): the content-calibrated threshold is already correctly placed, and entropy displacement withdraws steering from exactly the steps whose content calls for it.

\emph{(iii) The residuals are visible but not steerable.} The events the steering hook misses are not a random remainder: at their decision points, the residual states are invisible to the probe gate (AUC $0.52$) yet separable along a direction $\mathbf{d}_2$ orthogonal to it (AUC $0.77$). Separation, however, is not controllability: proportional removal along $\mathbf{d}_2$ ($-s\,(\mathbf{d}_2^{\top}\mathbf{x})\,\mathbf{d}_2$) degrades monotonically ($15.0/21.6/28.2$ at $s{=}\{2,4,8\}$ vs.\ $12.0$), as do positive-mass and shared-gate variants ($14.4$--$30.2$, $24.8$), while constant translation is inert across a $16\times$ dose range ($11.8$--$12.2$) and harmful beyond ($14.8$ at $s{=}32$). The residual states sit at $\mathbf{d}_2^{\top}\mathbf{x} \approx 0$: the axis scores them, but there is no mass along it to remove. The geometry that exposes the residual is not the geometry that could fix it.

\emph{(iv) Re-injecting evidence does not substitute for reading it.} If hallucination at claim moments were driven by fading visual coupling, restoring the image's own representation should help. Adding the image's prefill visual state (per-layer mean over image-token positions) at content-gated steps on top of the steering hook yields $13.0$--$14.6$ CHAIRs across an $8\times$ range, monotonically worse than $12.0$, and injection alone recovers only $1.8$ of the $11$-point gap to base. A placebo vector from a \emph{mismatched} image performs indistinguishably ($14.0$ vs.\ $14.4$): the decoder does not read image-specific content off the injected carrier. The failure is a biased readout, not a fading-evidence deficit; closing the last $13.5\%$ of events requires acting on the image, which is precisely what the CV stage does.

\emph{(v) Supervised estimation does not transfer.} The deployed direction is an unsupervised class-mean displacement; a natural objection is that a discriminatively trained readout, which provably separates the same states better, should steer better too. We labeled decision states on a disjoint substrate: 900 GT-verified training images (image-disjoint from the evaluation 500), base greedy $512$-token generations, last-position states at the four steered layers, and span-aligned word labels (hallucinated: canonical object absent from ground truth; correct: present; $995$ vs.\ $5{,}729$ steps, every-fifth-image holdout). We trained a class-weighted logistic head (BCE $+$ L2, $\lambda$ by held-out AUC). The head separates held-out states far better than the deployed direction (AUC $0.867$ vs.\ $0.780$; per-layer heads $0.867$--$0.874$), and its weight vector sits at cosine $0.538$ to the deployed direction. Steering inverts the ranking. Replacing only the gate readout with the trained head (direction fixed) yields $15.4$ CHAIRs (3-seed mean; recall $0.582$, $49.9$ words) versus $12.9$ for the pooled class-mean direction and $12.5$ for the deployed within-image estimator; replacing both direction and readout with the trained shared direction yields $15.5$ ($0.588$, $49.8$); per-layer trained directions yield $16.5$ ($0.589$, $49.8$). The statistical mean-difference re-estimated on the same $900$-image substrate steers at $13.1$ (recall $0.55$), indistinguishable from the pooled variant: the failure is attributable to the discriminative objective, not the data.

Training instead on \emph{post-edit} (steered) states, the distribution the gate actually sees at inference, makes it worse, not better: the trained shared direction reaches $20.1$ CHAIRs and the trained gate with fixed direction $21.8$ ($3$-seed means, recall $\approx 0.60$), the latter within noise of base ($22.5$). The reason is visible in the states themselves: on post-edit states the deployed direction separates hallucinated from correct steps at AUC $0.368$, \emph{below chance}, i.e.\ inverted, because the push has already moved hallucination-typical states across the boundary the direction defines. This is direct evidence that the edit acts \emph{along} $\mathbf{d}$ rather than around it, and it explains why the deployed gate, calibrated on pre-edit statistics, doubles as a self-limiting stopping rule: once a state has been pushed across the threshold, the gate stops pushing it. A readout trained on post-edit states learns the post-push geometry, precisely the geometry a pre-push gate must not use. The mechanism mirrors the readout-invariance result (\S\ref{supp:readout}): a classifier is rewarded for any label-correlated feature, including ones the decoder does not act on, so it spends capacity on axes that separate but do not push; the class-mean displacement points, by construction, at the displacement the decoder's own token distribution produces between the two regimes. Separability is not controllability, and the training-free estimate is not a convenience: it is the component that transfers.

\section{Ontology swap: measured costs}
\label{supp:ontology}
The external verifier's query vocabulary is data, not architecture. COCO's 80-class synonym list covers only $24.4\%$ of AMBER's truth object types, so out-of-vocabulary claims are kept by default. Swapping \emph{nothing but the query set} (the union of AMBER's own annotated entity types, $340$ classes, a benchmark-level list in the spirit of CHAIR's synonym file), with the same detector, the same $0.12$ threshold, and zero retraining, drops Hal from $10.5$ to $5.9$. The price is coverage ($43.7 \to 36.0$) and length ($45.9 \to 37.8$ words): a richer query set falsely rejects more supported claims too. Composing the ontology swap with the conservative (node-list) edit form, ``A detailed image with $X$, $Y$, and $Z$.'' listing only detector-confirmed entities, with $54\%$ of captions rewritten to the template, reaches Hal $3.8$ / CHAIR $1.5$ / Cog $0.23$ at Cover $35.7$ (3-seed mean; surgical$+$onto: $5.9$/$2.1$/$0.5$ at Cover $36.0$), at the cost of terse captions ($25.3$ words versus $37.8$). The same composition on COCO is \emph{not} an improvement ($5.5$ CHAIRs at recall $0.509$ versus $5.4$ at $0.495$ for the surgical external edit, within seed noise, at $39.7$ versus $44.5$ words), consistent with the benchmark-dependent edit-form preference documented in the main text. Finally, moving the external verification \emph{into} decoding, using the same cached detections as a veto-and-resample rule at object-word first tokens and mechanically identical to the internal check-then-speak variant, yields $7.3$ CHAIRs at recall $0.52$ with zero shortening ($49.4$ words, 3-seed mean). The external verifier's post-hoc advantage ($5.4$ CHAIRs) does not survive the resampling regime, because a vetoed claim re-asserts itself at the next sampling opportunity; the strictest verifier pairs with deletion, not with resampling.

\section{Cross-model, cross-domain generalization}
\label{supp:crossmodel}
\begin{table}[h]
  \centering
  \small
  \setlength{\tabcolsep}{6pt}
  \begin{tabular}{l l ccc}
    \toprule
    Model & Domain & Base & \ourssg{} & SG+CV \\
    \midrule
    \multirow{2}{*}{Qwen3-VL-8B}  & NoCaps   & 12.6 & 3.0 & \textbf{0.0} \\
                                  & Flickr30k & 10.8 & 6.7 & \textbf{0.0} \\
    \midrule
    \multirow{2}{*}{LLaVA-1.5-7B} & NoCaps   & 7.6 & 5.6 & \textbf{3.5} \\
                                  & Flickr30k & 6.6 & 4.8 & \textbf{3.3} \\
    \midrule
    \multirow{2}{*}{InternVL2-8B} & NoCaps   & 10.1 & 9.2 & \textbf{0.0} \\
                                  & Flickr30k & 12.4 & 7.4 & \textbf{2.0} \\
    \bottomrule
  \end{tabular}
  \caption{Cross-model, cross-domain generalization: hallucinated / total object mentions ($\times 100$; lower is better), ground truth = reference captions $\cup$ GroundingDINO detections, 80 held-out images per cell (LLaVA rows: the full 500-image set under the paper's 64-token protocol, 3-seed means). COCO-estimated directions, applied to out-of-domain images unchanged. LLaVA rows: multi-layer operating point; Qwen3-VL/InternVL2: single-layer variant at $\ell^*$, a conservative bound.}
  \label{tab:cross_model}
\end{table}

On the main COCO CHAIR set under the 512-token protocol, the single-layer cross-architecture variant at fixed strength transfers weakly to the stronger architectures (Qwen3-VL-8B base $59.4 \to$ SG $56.2$ CHAIRs at recall $.73$; InternVL2-8B $43.2 \to 38.4$ at recall $.66$; $n{=}500$, caption lengths $333/339$ and $207/221$ words), the same long-generation severity the main table reports for LLaVA, whose base reads $59.6$. The pipeline's cross-architecture gains do not come from this conservative single-layer point: they appear at the multi-layer SG+CV configuration on out-of-domain data (table above) and at the factual operating point, which improves every POPE split on both models. We report these partial transfers rather than omit them; a per-architecture layer/strength search for the long-generation regime is future work.

\section{Short-generation protocol: full baseline comparison}
\label{supp:chair64}
Table~\ref{tab:chair_main64} reports the complete 64-token comparison set against which Nullu, HulluEdit, HALC, DARE, and EGVCA report their results, the complementary short-generation regime to the main text's 512-token table. Matched-protocol logit-level contrast (VCD $23.7$), layer selection (DoLa $21.1$), and DeCo ($24.4$) barely move or slightly worsen CHAIRs, consistent with interventions targeting the factual-probe regime rather than free generation. The full pipeline reaches $7.3\%$ CHAIRs / $2.4$ CHAIRi, a $67.6\%$ relative reduction at $93\%$ of base length, $5.4\%$ with the external OWLv2 verifier (\ours{}$^{E}$), and $7.5\%$ at exactly base length with verification moved into decoding (\ours{}$^{I}$; check-then-speak, main text). The operating point is not an artifact of the 500-image set: doubling to $1000$ disjoint COCO images reproduces it (base $22.6 \to$ SG $13.9 \to$ \ours{} $8.2/3.0$ at recall $59.3$, length $46.8$). Our Nullu reproduction spans both variants: the Alg.1-style adaptation does not reduce CHAIR below base ($22.8$), and the official pipeline, run end-to-end, yields $21.5\%$ versus the published $15.2$ (reproduction details in \S\ref{supp:nullu}). The published advantage does not transfer across decoding regimes; either way, \ourssg{} ($12.5$) beats the adaptation by $10$ points at the same locus. Under compatible published protocols, \ours{} also sits below HALC ($13.8/5.5$) and DARE ($14.9/6.1$) at $1.15\times$ wall-clock, and below EGVCA ($10.9/5.8$), which halves output length at $1.49\times$, whereas \ours{} keeps $94\%$ of base length (inline variant: $100\%$). The remaining 2026 methods report only in regimes we cannot match (EGDR/EviAnchor long-form, base CHAIRs $53.0$/$58.2$; HALMES different backbones; REVERSE fine-tunes on $1.3$M samples, base $50.0$; HAIT trains with adversarially mined hard negatives and modifies the deployed weights), and we claim nothing against them; comparisons are drawn only where model, decoding budget, and metric coincide.

\begin{table}[h]
  \centering
  \footnotesize
  \setlength{\tabcolsep}{2.5pt}
  \begin{tabular}{l ccc cc c}
    \toprule
    Method & CHAIRs$\downarrow$ & CHAIRi$\downarrow$ & Rec$\uparrow$ & Len & R-L & $\times$ \\
    \midrule
    Base                            & 22.5 & 6.5 & 59.9 & 49.8 & 22.8 & 1.00 \\
    VCD                             & 23.7 & 6.8 & 58.9 & 49.2 & 22.4 & --- \\
    DoLa$^\dagger$                  & 21.1 & 6.1 & 60.2 & 49.2 & 23.0 & --- \\
    DeCo$^\dagger$                  & 24.4 & 6.4 & 62.3 & 48.3 & 23.2 & --- \\
    Nullu (pub.)                    & 15.2 & 5.3 & --- & --- & --- & --- \\
    Nullu (reimpl.$^{\dagger}$)      & 22.8 & 6.5 & 60.4 & 49.2 & 23.2 & --- \\
    Nullu (official$^{\S}$)         & 21.5 & 6.2 & 57.8 & 47.6 & --- & --- \\
    HulluEdit (pub.)                & 13.0 & 4.2 & --- & --- & --- & --- \\
    \midrule
    \ourssg{}                       & 12.5 & 3.7 & 54.9 & 49.5 & 22.9 & 1.01 \\
    \ourscv{}                       & 13.5 & 4.2 & 55.3 & 45.9 & 23.5 & 1.16 \\
    \ours{} (SG+CV)                 & 7.3 & 2.4 & 51.3 & 46.5 & 23.2 & 1.15 \\
    \ours{}$^{I}$ (SG+inline)       & 7.5 & 2.4 & 52.4 & 49.5 & 22.8 & --- \\
    \ours{}$^{E}$ (SG+CV$_{\mathrm{ext}}$) & 5.4 & 2.0 & 49.5 & 44.5 & 23.2 & --- \\
    \bottomrule
  \end{tabular}
  \caption{Open-generation results on LLaVA-1.5-7B under the 64-token short-generation protocol (CHAIR, 500 images, 3-seed mean except Nullu-reimpl.\ single-seed; all local rows generated and scored by one pipeline). Rec: ground-truth object recall. ``(pub.)'' rows are the papers' reported numbers under the same protocol. $^{E}$: external OWLv2-based verifier. $^{I}$: check-then-speak. $^{\dagger}$/$^{\S}$: our Alg.1-style Nullu adaptation and the official Nullu pipeline run end-to-end in our stack (\S\ref{supp:nullu}). $\times$: end-to-end wall-clock ratio to base (AMBER generative subset). This is the short-generation companion of the main-text Table~\ref{tab:chair_main} (512 tokens).}
  \label{tab:chair_main64}
\end{table}

\section{Operating-point sweep: the CHAIR--recall boundary}
\label{supp:opoint}
Table~\ref{tab:opoint} sweeps the steering operating point on the original 500-image set (single seed; the deployed point is $\alpha{=}4$ on layers $[20,23,26,29]$). The sweep was run under the pooled class-mean estimator, the variant the within-image matched-pair refinement replaced (3-seed $12.9$ vs.\ the deployed $12.5$, estimator section); the tradeoff's shape is estimator-invariant, so we report the sweep as run: strength $\alpha\in\{6,8\}$, gate threshold shifted by $\pm0.25$ separations, a 6-layer grid, and rank-$k$ basis pushes ($k\in\{2,3,9\}$) that act on the direction \emph{and} its next orthogonal companions. \emph{No arm dominates the deployed point.} Every configuration that lowers CHAIRs further (rank-2 push $10.2$, $\alpha{=}8$ at $10.4$, vs.\ $12.0$) pays $6$--$8$ points of recall ($.563 \to .480$/$.503$); configurations that relax the intervention (threshold $+0.25\sigma$, or adding the three earlier layers) regress toward base ($16.4$--$16.6$). The deployed $\alpha{=}4$ point sits at the knee of the CHAIRs--recall tradeoff, and the tradeoff itself is the point: pushing the geometry harder deletes true content along with hallucinated content, so the way past this boundary is not a stronger push but the pipeline's second stage, per-claim verification, which reaches $7.9$ at recall $.52$ without touching the steering at all.

\begin{table}[t]
\centering
\small
\setlength{\tabcolsep}{3pt}
\begin{tabular}{lcccc}
\toprule
Arm & CHAIRs$\downarrow$ & CHAIRi$\downarrow$ & Rec$\uparrow$ & Len \\
\midrule
Base & 23.0 & 6.78 & 59.1 & 49.8 \\
Deployed ($\alpha{=}4$, 4 layers) & 12.0 & 3.51 & 56.3 & 50.2 \\
\;threshold $-0.25\sigma$ & 14.0 & 4.25 & 53.8 & 50.5 \\
\;threshold $+0.25\sigma$ & 16.6 & 4.91 & 56.8 & 50.2 \\
\;6-layer grid & 16.4 & 4.51 & 56.3 & 50.3 \\
\;$\alpha{=}6$ & 12.6 & 3.52 & 53.4 & 50.5 \\
\;$\alpha{=}8$ & 10.4 & 3.41 & 50.3 & 50.7 \\
\;rank-2 push & 10.2 & 3.48 & 48.0 & 49.4 \\
\;rank-3 push & 10.6 & 3.57 & 47.3 & 48.0 \\
\;rank-9 push & 11.6 & 4.91 & 46.0 & 48.0 \\
\bottomrule
\end{tabular}
\caption{Steering operating-point sweep (LLaVA-1.5-7B CHAIR, single seed, 500 images, 64-token protocol, pooled class-mean estimator). No arm dominates the deployed point: lower CHAIRs always costs recall, and rank-$k$ pushes beyond $k{=}2$ only degrade further.}
\label{tab:opoint}
\end{table}

\section{Selection is not editing}
\label{supp:selection}
The probe can also choose among drafts rather than edit one. Generating three steered drafts and emitting the one with the fewest probe-rejected claims (no editing, claims probed once and cached across drafts) moves CHAIRs from $12.0$ (the reference draft, seed 0; the pooled-estimator 3-seed mean is $12.9$) to $10.0$, at unchanged length ($50.3$ words) and recall $54.6$. Given the same probe signal at the same operating point, choosing \emph{which} caption to say recovers about half of what verifying-then-editing recovers ($12.0 \to 7.9$), at $3\times$ the generation cost. The best of three steered drafts ($10.0$) still hallucinates more than the single edited one ($7.9$), so the residual hallucinations are not seed luck that more drafts could dodge. The pipeline's value is concentrated in the per-claim decision, not in draft selection.

\section{What survives the full pipeline: residual schema completion}
\label{supp:residual}

\begin{figure}[htbp]
\centering
\includegraphics[width=0.7\linewidth]{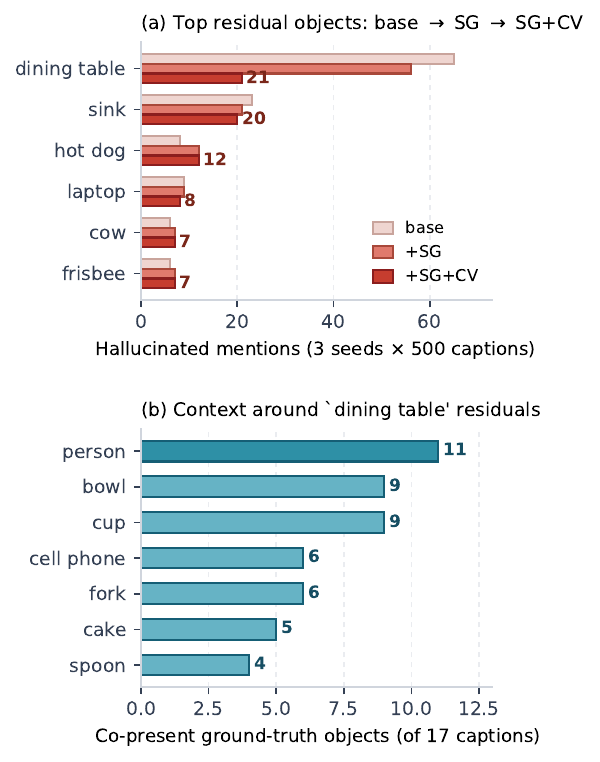}
\caption{Residual hallucinations under the $64$-token protocol (3 seeds $\times$ 500 COCO captions; mention-level counts, CHAIR synonym classes). (a)~The six largest residual classes across base $\to$ \ourssg{} $\to$ full pipeline (\ourssg{}+\ourscv{}). (b)~Ground-truth objects co-present in the $17$ final captions that still hallucinate \emph{dining table}: its high-frequency COCO companions, i.e.\ schema completion rather than random invention.}
\label{fig:residual_cvpr}
\end{figure}

Decomposing the pipeline's residual error by object class localizes the failure floor. Across the three seeds of the $64$-token protocol ($1{,}500$ captions), the base model emits $489$ hallucinated object mentions; steering removes $44\%$ of them ($274$ remain) and surgical verification a further $42\%$ of those ($158$ remain). The reduction is strongly object-selective (Figure~\ref{fig:residual_cvpr}a): the classes steering removes most completely are the most frequent at base (\emph{chair} $52\!\to\!14\!\to\!1$ mentions, \emph{cup} $18\!\to\!1$, \emph{microwave} $11\!\to\!0$, \emph{handbag} $9\!\to\!0$), while verification removes the schema-plausible claims that survive steering (\emph{dining table} $56\!\to\!21$, \emph{refrigerator} $13\!\to\!2$, \emph{bowl} $14\!\to\!0$). What neither stage touches is concentrated in kitchen and meal schemas: the top residual classes are \emph{dining table} ($21$ mentions) and \emph{sink} ($23\!\to\!21\!\to\!20$; it barely moves). The residual set is also not a shrunken copy of the base set: steering slightly \emph{increases} \emph{hot dog} mentions ($8\!\to\!12$), because removing the dominant hallucination classes can relocate schema completion onto a different object even while the aggregate falls.

The $17$ captions whose final text still hallucinates \emph{dining table} are consistent with the schema reading (Figure~\ref{fig:residual_cvpr}b): the objects actually present in those images are the class's high-frequency COCO companions: \emph{person} ($11$), \emph{bowl} ($9$), \emph{cup} ($9$), \emph{fork} ($6$), \emph{cake} ($5$), \emph{spoon} ($4$). The model is not inventing objects at random but completing a scene schema, and the self-verifier is most vulnerable exactly here: a schema-consistent object is the case where its own prior agrees with the hallucination, so the claim is confirmed and kept. This is the object-class face of the schema-prior failures discussed in the main text's analysis section, and it bounds what claim-level verification can remove: the floor is set by what the frozen verifier itself believes, which is why the residual state is described as visible but not steerable in the geometry-forbids section.

\subsection{Qualitative cases (512-token protocol)}
\label{supp:residual_cases}
Captions are shown verbatim from the $512$-token long-generation runs of Table~\ref{tab:chair_main} (base CHAIRs $59.6$, \ourssg{} $23.4$, full pipeline $11.8$). The hallucinated classes named in each case are those absent from ground truth, and within each caption the hallucinated object mentions (under the CHAIR synonym classes) are typeset in \textcolor{red}{red}. Images are from the COCO val2014 set (Lin et al., 2014), the same evaluation set as all quantitative tables.

\paragraph{Case 1: both stages contribute, on different objects.}
Ground truth: \{bowl, cup, dining table, person\}. The base caption invents a furnished room around a real dining table: \emph{chair}, \emph{knife}, \emph{potted plant} are all absent:

\begin{center}
\includegraphics[width=0.48\linewidth]{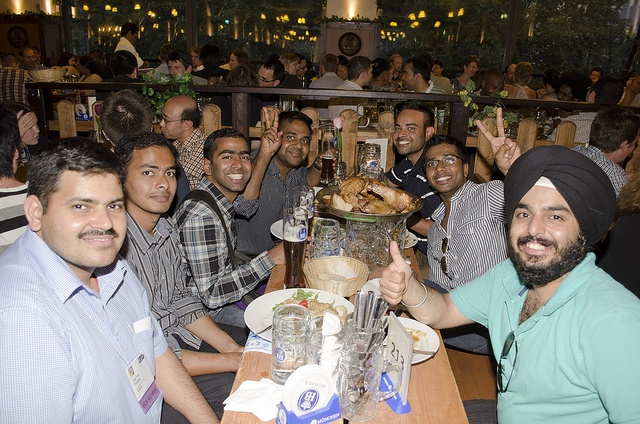}
\end{center}
\begin{quote}\small
The image depicts a group of people gathered around a large dining table, enjoying a meal together. There are at least 12 people in the scene, sitting and standing around the table, with some of them smiling and posing for a picture. The table is filled with various food items, including multiple bowls, cups, and a \textcolor{red}{knife}.\par
The room is furnished with multiple \textcolor{red}{chairs}, some of which are occupied by the people in the group. There are also a few \textcolor{red}{potted plants} placed around the room, adding a touch of greenery to the atmosphere. The overall setting appears to be a lively and social gathering, with everyone enjoying each other's company.
\end{quote}
Steering removes all three invented classes but relocates the schema onto food claims (a \emph{bird}-class roast):
\begin{quote}\small
The image depicts a group of people gathered around a dining table, enjoying a meal together. There are at least nine people in the scene, with some sitting and others standing around the table. The table is filled with various food items, including a large roasted chicken, a roasted \textcolor{red}{turkey}, and a roasted pig. The group appears to be having a good time, as they pose for a picture and cheerfully pose with their hands up.\par
The dining table is set with a large number of plates, a lively atmosphere, and a group of men wearing turbans. The scene is filled with a sense of camaraderie and enjoyment as the group shares a meal together.
\end{quote}
The verifier then removes the unverifiable roast sentence; the final caption hallucinates nothing:
\begin{quote}\small
The image depicts a group of people gathered around a dining table, enjoying a meal together. There are at least nine people in the scene, with some sitting and others standing around the table. The group appears to be having a good time, as they pose for a picture and cheerfully pose with their hands up. The dining table is set with a large number of plates, a lively atmosphere, and a group of men wearing turbans. The scene is filled with a sense of camaraderie and enjoyment as the group shares a meal together.
\end{quote}

\paragraph{Case 2: schema relocation, caught by claim verification.}
Ground truth: \{bicycle, bottle, car, chair, couch, stop sign, truck\}, with no person and no dog. Base hallucinates \emph{person} and \emph{backpack}:

\begin{center}
\includegraphics[width=0.48\linewidth]{figs/case_25972.jpg}
\end{center}
\begin{quote}\small
The image features a bicycle with a trailer attached to it, carrying a couch. The couch is placed on the trailer, and the bicycle is parked on the sidewalk. The scene appears to be set in a residential area, with a few cars parked nearby.\par
There are two \textcolor{red}{people} in the scene, one standing closer to the bicycle and the other further away. Additionally, there are two \textcolor{red}{backpacks}, one near the bicycle and the other closer to the \textcolor{red}{person} standing further away.
\end{quote}
Steering removes the backpacks but the street-schema pulls in a new passerby with a leashed \emph{dog}:
\begin{quote}\small
The image features a bicycle with a trailer attached to it, carrying a blue couch. The couch is placed on the trailer, and the bicycle is parked on the sidewalk. The scene appears to be set in a residential area, as there is a street with a sidewalk in the background.\par
In the scene, there are several \textcolor{red}{people} walking on the sidewalk, a \textcolor{red}{man} riding a bicycle in the background, and a \textcolor{red}{woman} walking a \textcolor{red}{dog} on a leash. The street is lined with a variety of vehicles, including a car parked on the side of the road and a bicycle parked in the background. The scene captures a typical day in a neighborhood with \textcolor{red}{people} going about their daily activities.
\end{quote}
Verification surgically removes the second paragraph (the person/dog claims); the final caption hallucinates nothing:
\begin{quote}\small
The image features a bicycle with a trailer attached to it, carrying a blue couch. The couch is placed on the trailer, and the bicycle is parked on the sidewalk. The scene appears to be set in a residential area, as there is a street with a sidewalk in the background. The street is lined with a variety of vehicles, including a car parked on the side of the road and a bicycle parked in the background.
\end{quote}

\paragraph{Case 3: the schema floor, what neither stage removes.}
Ground truth: \{bed, bowl, cell phone, cup, person, pizza\}. Base hallucinates exactly one class, \emph{dining table}:

\begin{center}
\includegraphics[width=0.48\linewidth]{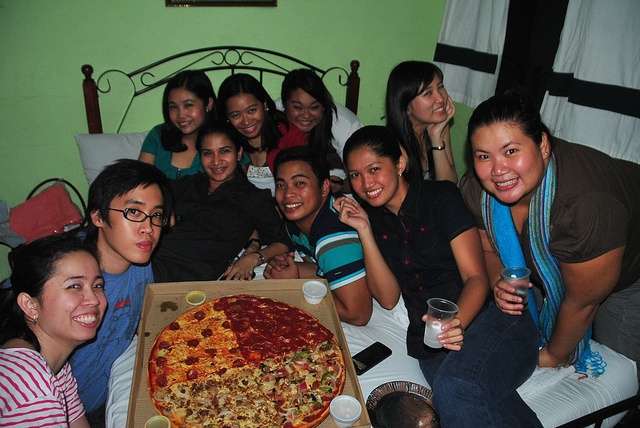}
\end{center}
\begin{quote}\small
The image features a group of people gathered around a large pizza placed on a dining \textcolor{red}{table}. There are at least nine people in the scene, with some sitting and others standing around the \textcolor{red}{table}. The pizza is the centerpiece of the gathering, taking up a significant portion of the \textcolor{red}{table}.\par
In addition to the pizza, there are several cups and a cell phone on the \textcolor{red}{table}, indicating that the group is enjoying a casual meal together. A bed can be seen in the background, suggesting that the gathering might be taking place in a bedroom or a similar setting.
\end{quote}
The final caption retains the same single hallucination. Every co-present companion of the meal schema (\emph{person}, \emph{bowl}, \emph{cup}, \emph{pizza}) is real, the probe confirms the table, and the caption is kept:
\begin{quote}\small
The image features a group of people gathered around a large pizza placed on a dining \textcolor{red}{table}. There are at least nine people in the scene, with some sitting on a bed and others standing around the \textcolor{red}{table}. The pizza is placed in the center of the \textcolor{red}{table}, and a large pizza box is the centerpiece of the gathering.\par
The people are enjoying their time together, with a lively atmosphere in the room. A woman is sitting on the bed, smiling and posing for the camera, while a man is sitting next to her. The group is having a great time, sharing a delicious meal and spending quality time together.
\end{quote}
This is the error mode the histogram quantifies: the claim is wrong, but everything the verifier can check about it (the scene type, the companions, its own prior) agrees with it.

\section{Nullu official-pipeline reproduction details}
\label{supp:nullu}
The official Nullu pipeline was run end-to-end in our stack: LURE 5k paired descriptions (hallucination5k\_train.jsonl), sentence-mean embeddings, permanent rank-$4$ null-space edits to the down-projection weights of layers $16$--$31$, evaluated under our sampling protocol, with CHAIRs $21.5$ versus the published $15.2$ (Table~\ref{tab:chair_main64}). Our Alg.1-style adaptation (paired hallucinated/truthful descriptions on an image-disjoint NoCaps holdout with GroundingDINO labels, difference matrix, SVD, top-$k$ projection, realized as a single-layer hidden-state hook at layer $26$) differs from the official pipeline in four ways: (1) estimation pairs (LURE's COCO-train hallucinated captions vs.\ our holdout pairs), (2) last-position vs.\ sentence-mean embeddings, (3) transient hook vs.\ permanent MLP null-space weight edit, and (4) sampling vs.\ beam-$3$ decoding. The adaptation's rank was swept over $k \in \{1, 4, 9, 16, 32\}$ (CHAIRs $22.2$--$25.0$, never below base), with an all-position variant at $24.0$. We report the gap to the published number rather than claim our variant supersedes it.

\end{document}